\documentclass[letterpaper]{article} 
\usepackage{aaai2027}  
\usepackage[hyphens]{url}  
\usepackage{graphicx} 
\usepackage{natbib}  
\usepackage{caption} 
\usepackage{algorithm}

\usepackage{newfloat}
\usepackage{listings}
\DeclareCaptionStyle{ruled}{labelfont=normalfont,labelsep=colon,strut=off} 
\floatstyle{ruled}
\newfloat{listing}{tb}{lst}{}
\floatname{listing}{Listing}

\usepackage{booktabs}

\usepackage{algpseudocode}
\usepackage{subfigure}
\usepackage{amsmath,amssymb,amsfonts}
\usepackage{amsthm}
\usepackage{multirow}
\usepackage{tabularx}
\usepackage{array}
\usepackage{makecell}
\usepackage[table,dvipsnames]{xcolor}
\usepackage{bm}
\usepackage{tikz}
\usetikzlibrary{arrows.meta,positioning,fit,calc,shapes.geometric}

\newtheorem{theorem}{Theorem}

\newcommand{\method}{AsymOOD}
\newcommand{\R}{\mathbb{R}}
\newcommand{\Din}{\mathcal{D}_{\mathrm{in}}}

\newcommand{\Daux}{\mathcal{D}_{\mathrm{aux}}}
\newcommand{\Pin}{P_{\mathrm{in}}}

\newcommand{\Yin}{\mathcal{Y}_{\mathrm{in}}}

\definecolor{proshade}{RGB}{222,222,255}
\definecolor{headblue}{RGB}{67,114,196}
\definecolor{tailgreen}{RGB}{78,154,104}
\definecolor{oodred}{RGB}{196,84,74}
\definecolor{auxorange}{RGB}{219,145,67}
\definecolor{lightpanel}{RGB}{246,247,249}
\newcommand{\best}[1]{\textbf{#1}}
\newcommand{\second}[1]{\underline{#1}}
\newcommand{\procell}[1]{\cellcolor{proshade}#1}

\title{Asymmetric Perturbation for Long-Tailed Out-of-Distribution Detection}

\author {
    Yunfan Zhang\textsuperscript{\rm 1},
    Yiu-ming Cheung\textsuperscript{\rm 1}\thanks{Corresponding Author},
    Yufei Peng\textsuperscript{\rm 1},
    Mingjie Zhao\textsuperscript{\rm 1},
    Weifeng Su\textsuperscript{\rm 2}
}
\affiliations {
    \textsuperscript{\rm 1}Department of Computer Science, Hong Kong Baptist University, Hong Kong SAR, China\\
    \textsuperscript{\rm 2}Guangdong Provincial Key Laboratory of IRADS, Beijing Normal-Hong Kong Baptist University, Zhuhai, China\\
    \{csyfzhang, ymc, csyfpeng, mjzhao\}@comp.hkbu.edu.hk, wfsu@bnbu.edu.cn
}

\begin{document}

\maketitle

\begin{abstract}
Long-tailed out-of-distribution (OOD) detection requires identifying OOD samples while preserving the long-tailed in-distribution (ID) recognition. Since head classes contain many more training samples than tail classes, the model tends to assign unseen OOD inputs to dominant head classes. Conversely, the scarce training samples of tail classes cover only a limited portion of the underlying tail distributions, causing unobserved tail variations to receive low ID confidence and be incorrectly detected as OOD. These coupled misclassifications expose complementary gaps between head, tail, and auxiliary OOD samples. Therefore, we propose \method{}, a plug-in framework that alleviates the two generalization gaps, i.e., the gap from auxiliary to real OOD data, and the gap between empirical and real tail data, through asymmetric feature perturbations. Specifically, Exposing Head-Near Outliers (EHNO) creates harder auxiliary OOD examples associated with head classes to reduce OOD-to-head misclassification, while Expanding Distributional Features for Tail (EDFT) promotes robustness around scarce tail samples to reduce their false detection. Our analysis provides a conditional risk bound for the separate OOD and tail perturbation neighborhoods. Experiments across multiple vanilla methods and datasets show that \method{} generally improves OOD detection while maintaining competitive ID classification.

\end{abstract}

\begin{links}
    \link{Code}{https://github.com/Yunfan-Zhang/AsymOOD}
\end{links}

\section{Introduction}

\begin{figure}[t]
\centering
\includegraphics[width=0.46\textwidth]{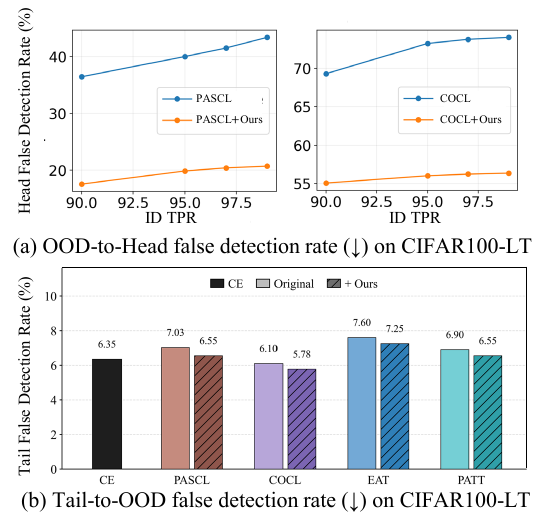}
\caption{False detection rates on CIFAR-100-LT with SVHN as OOD data. (a) Rate at which OOD samples are assigned to head classes as the ID true positive rate (TPR) varies. (b) Rate at which tail samples are detected as OOD.}
\label{fig:intro}
\end{figure}

Machine learning systems in open-world environments often encounter inputs outside the training classes. Out-of-distribution (OOD) detection identifies such inputs and is important in autonomous driving~\cite{wang2025application}, financial fraud~\cite{ren2024heterophilic}, and medical image analysis~\cite{JuLie_Delving_MICCAI2025}. In practice, however, the in-distribution (ID) training data are often long-tailed~\cite{zhang2023deep,peng2026improving,peng2026semantic}, where head classes contain many samples and dominate the feature space, whereas tail classes contain few samples and cover only a small part of their distributions. Figure~\ref{fig:intro} shows how the ID imbalance produces two coupled unfairnesses of the model. It can be observed in Figure~\ref{fig:intro} (a) that OOD samples mistakenly accepted as ID tend to be classified as head classes. In Figure~\ref{fig:intro} (b), tail inputs also receive a high false detection rate by most models trained on long-tailed data.

Existing long-tailed OOD methods mainly use auxiliary OOD data through outlier exposure (OE)~\cite{hendrycksdeep} or outlier class learning (OCL)~\cite{miao2024out}, together with feature separation and tail augmentation~\cite{wang2022partial,miao2024out,wei2024eat}. Although these methods improve OOD separation or tail recognition, few of them explicitly address both aforementioned phenomena from the perspective of generalization, as auxiliary OOD data may not represent real OOD data, and scarce tail samples reveal only a small part of the true tail distribution. Distribution-prior calibration methods~\cite{jiang2023detecting,liu2024rethinking} instead mitigate class-dependent prediction bias induced by long-tailed training, yet they leave the empirical-to-real coverage gaps in both auxiliary OOD and tail data unaddressed, limiting their generalization ability.

We further examine these two phenomena on CIFAR-100-LT with real OOD data, as illustrated in Figure~\ref{fig:intro}. As the model accepts more ID samples in Figure~\ref{fig:intro}(a), a large and increasing fraction of real OOD samples is assigned to head classes. Meanwhile, as shown in Figure~\ref{fig:intro}(b), existing long-tailed OOD methods still assign high OOD scores to many tail-class samples, suggesting that OOD training can interfere with fragile tail decision boundaries. \textit{These observations show that long-tailed OOD detection contains a coupled problem between head, tail, and OOD data.} By analyzing these relationships, we identify two gaps that need to be addressed from a generalization perspective. The first gap lies in the auxiliary OOD data, as they are only a proxy for real-world OOD data, which cannot effectively represent the broad range of OOD distributions. As the model trained on long-tailed data cannot generalize well on real OOD data, it tends to classify the OOD data as the dominant head class. Meanwhile, the observed empirical tail distributions during training are a subset of the real ones that appear at test time, leading to an under-estimated tail distribution which is squeezed by other classes. Therefore, samples in the tail classes are more frequently detected as OOD. However, reusing the same scarce tail samples may make the model memorize the limited tail distributions while still leaving the broad tail variations undercovered.

To this end, we propose a novel method for long-tailed OOD detection, AsymOOD, which is composed of two adaptation strategies that are tailored to alleviate the above two gaps, respectively. For the auxiliary-to-real OOD gap that makes the model tend to predict OOD data as head, \emph{Exposing Head-Near Outliers (EHNO)} perturbs the auxiliary OOD features toward the decision regions of head classes to construct harder outliers, which enhances OOD discrimination and generalization near head boundaries and regularizes dominant predictions on head classes. For the empirical-to-real tail gap, which aggravates the problem of tail samples being rejected as OOD, \emph{Expanding Distributional Features for Tail (EDFT)} learns bounded feature perturbations for tail samples to enlarge and protect the tail distribution from the head and OOD data. Both EHNO and EDFT can be easily integrated into existing methods during training. Extensive experiments on various datasets demonstrate the superiority of the proposed AsymOOD.

The main contributions of this paper are three-fold:
\begin{itemize}
    \item We empirically reveal the paired OOD-to-head and tail-to-OOD problems, and formulate long-tailed OOD detection as a coupled coverage problem arising from limited auxiliary OOD and tail training data with auxiliary-to-real OOD gap and empirical-to-real tail gap.
    
    \item To alleviate the gaps in OOD and tail data, we propose \method{}, a plug-in framework that tackles the gaps through perturbation separately. Specifically, EHNO enhances the separation between head and OOD regions, while EDFT alleviates the compressed distribution of tail.
    
    \item Our analysis derives a conditional risk bound for the two perturbation neighborhoods. Experiments across multiple methods demonstrate the superiority of \method{}. 
    
\end{itemize}

\section{Related Work}

\textbf{OOD Detection with Auxiliary OOD data.}
Both OE~\cite{hendrycksdeep} and OCL train models using auxiliary OOD data, representing a widely used paradigm for OOD detection. However, their effectiveness is constrained by the mismatch between auxiliary OOD data and the unseen OOD distributions encountered at test time. DAL~\cite{wang2023learning} and W-DOE~\cite{wang2025w} perturb auxiliary OOD features or model parameters to train against worst-case distributions around auxiliary OOD data. PFS~\cite{wu2025pursuing} learns an orthogonal OOD subspace for better separation, while VPC~\cite{xia2026vpc} employs equiangular basis vectors for ID and OOD data. CWOOD~\cite{11410060} studies wild OOD detection from instance and distribution perspectives. These approaches broaden the separation between OOD and other classes, but they do not specifically address the coverage gap for unknowns near the regions of head classes or the limited feature coverage of tail classes. In contrast, \method{} applies asymmetric perturbations through two separate branches perturbing auxiliary OOD features predicted as head classes and tail ID features in distinct directions and works with both OE and OCL.

\textbf{Long-Tailed OOD Detection.}
Long-tailed OOD detection combines imbalanced ID recognition with OOD detection. PASCL~\cite{wang2022partial} separates tail and OOD features through partial and asymmetric contrastive learning. COCL~\cite{miao2024out} calibrates outlier-class learning for imbalanced recognition, while EAT~\cite{wei2024eat} learns multiple outlier classes and uses tail-oriented augmentation. ImOOD~\cite{liu2024rethinking} corrects OOD detection and tail recognition through class-dependent detection bias. PATT~\cite{he2025long} uses contrastive learning and feature calibration to preserve ID classification, and DARL~\cite{zhang2025darl} generates pseudo-OOD data with CutMix~\cite{yun2019cutmix} and Mixup~\cite{zhang2018mixup}. These methods address decision bias or feature separation, but do not explicitly tackle the auxiliary-to-real OOD and empirical-to-real tail gaps from a generalization perspective. 

\begin{figure*}[t]
    \centering
    \includegraphics[width=0.95\textwidth]{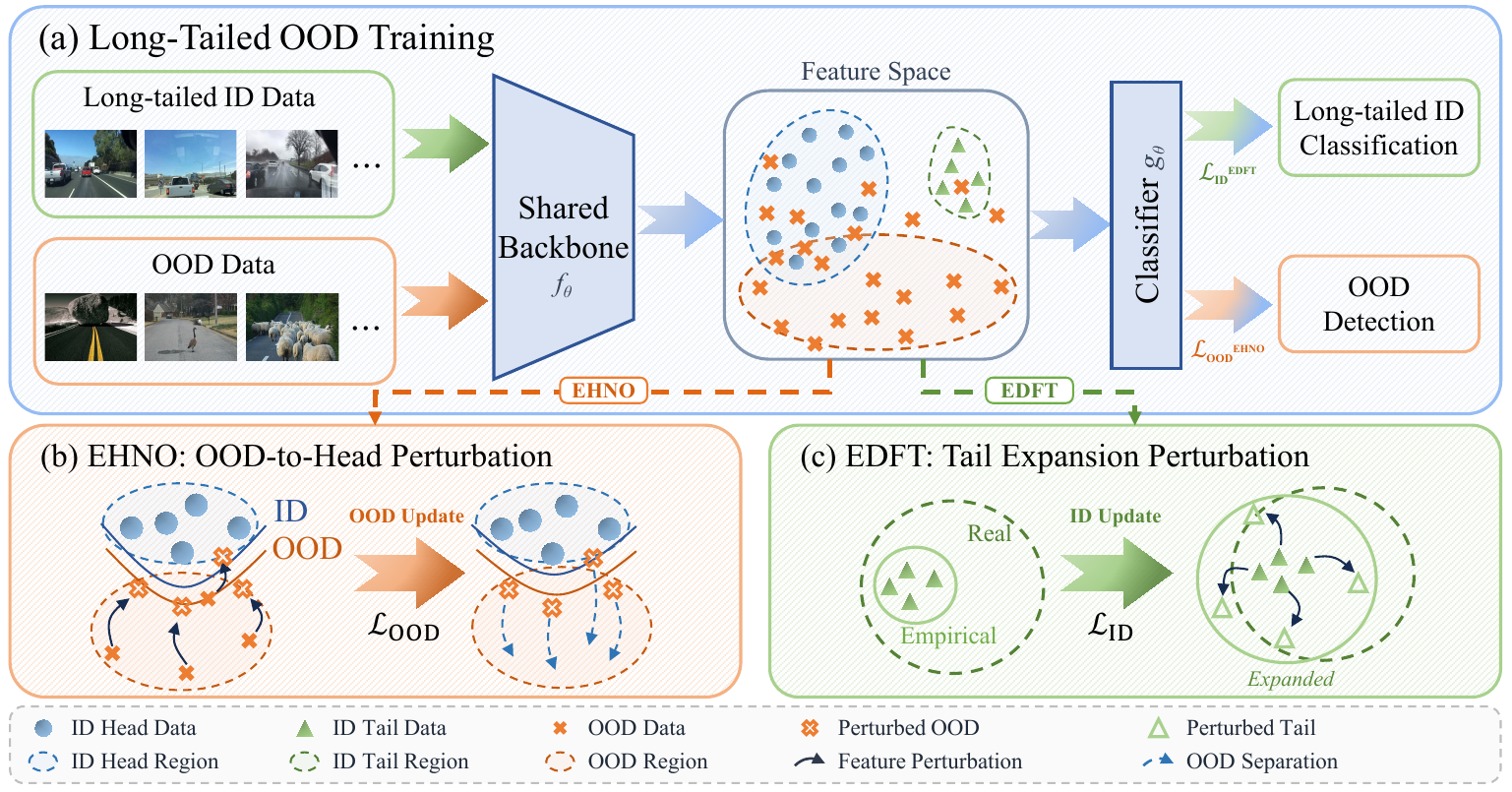}
    \caption{Overview of \method{}. (a) The framework is composed of two asymmetric adaptations for long-tailed OOD detection. (b) EHNO perturbs selected auxiliary OOD features toward head class regions and applies the OOD loss to enhance head-OOD separation. (c) EDFT searches for worst-case perturbations of tail features in the ID branch to expand empirical tail coverage.}
    \label{fig:method_framework}
\end{figure*}

\section{Preliminaries}

Let $\Din=\{(\mathbf{x}_i,\mathbf{y}_i)\}_{i=1}^n$ be a long-tailed ID training set sampled from the ID distribution $\Pin$, with label space $\Yin=\{1,\ldots,K\}$. The number of samples per class follows $n_1\geq\cdots\geq n_K$. The head and tail class sets, denoted by $\mathcal{H}$ and $\mathcal{T}$, are determined by class frequency. 
$\mathcal{D}_{\mathrm{aux}}=\{\tilde{x}_j\}_{j=1}^{m}$ and
$\mathbf{Y}^{\mathrm{out}}_{\mathrm{aux}}$ denote auxiliary OOD
samples from $P_{\mathrm{aux}}$ and their labels used by the OOD
objective to distinguish OOD data from ID classes.
$P_{\mathrm{OOD}}$ denotes the unseen real OOD distribution, which
is assumed not to be fully covered by $P_{\mathrm{aux}}$. The model consists of an encoder $f_\theta:\mathcal{X}\rightarrow\mathbb{R}^{d}$ and a classifier $g_\theta:\mathbb{R}^{d}\rightarrow\mathbb{R}^{K'}$.
For an ID input $\mathbf{x}_i$, $\mathbf{h}_i=f_\theta(\mathbf{x}_i)$ and $\mathbf{z}_i=g_\theta(\mathbf{h}_i)$ denote its feature and logits. We analogously use $\tilde{\mathbf{h}}_j$ and $\tilde{\mathbf{z}}_j$ for auxiliary OOD inputs, and denote the logits obtained from all corresponding samples as $\mathbf{Z}_\mathrm{in}$ and $\tilde{\mathbf{Z}}_\mathrm{aux}$.

Existing long-tailed OOD methods combine an ID objective $\mathcal L_{\mathrm{ID}}$ and an auxiliary OOD objective $\mathcal L_{\mathrm{OOD}}$. The general loss form can be written as:
\begin{equation}
   \mathcal L
   =
   \mathcal L_{\mathrm{ID}}
   +
   \lambda_{\mathrm{OOD}}\mathcal L_{\mathrm{OOD}},
    \label{eq:ori_objective}
\end{equation}
where $\lambda_{\mathrm{OOD}}$ controls the OOD objective. Here $\mathcal L_{\mathrm{ID}}$ denotes the ID-side objective inherited from the existing methods. $\mathcal{L}_{\mathrm{OOD}}$ in long-tailed OOD detection mainly uses OE or OCL for OOD training. In OE, the shared label for auxiliary OOD data is the uniform distribution vector $\mathbf{y}^\mathrm{oe} = \{ 1/K, \dots, 1/K\}$ $\in \R^{K'}$ and the number of elements equals the number of classes $K$, i.e., $K'=K$, which discourages confident prediction of any ID class. In OCL, each auxiliary OOD sample receives a one-hot label $\mathbf{y}^\mathrm{ocl}$ for one of the additional outlier classes, with $K' > K$, i.e., $y^\mathrm{ocl}_{c_j} = 1$ and $c_j > K$. They can be formulated as:

\begin{equation}\label{eq:Lood}
\mathcal{L}_{\mathrm{OOD}}(\tilde{\mathbf{Z}}_\mathrm{aux},\mathbf{Y^\mathrm{out}_\mathrm{aux}})= \frac{1}{m}\sum_{j=1}^{m}
\left\{ 
\begin{array}{lc}
    \operatorname{CE}(\tilde{\mathbf{z}}_j,\mathbf{y}^\mathrm{oe}), & \text{if} \ \ \text{OE} \\
    \operatorname{CE}(\tilde{\mathbf{z}}_j,\mathbf{y}^\mathrm{ocl}), &  \text{else if} \ \ \text{OCL} \\
\end{array}
\right.
\end{equation}
where CE$(\mathbf{z},\mathbf{y})$ denotes cross-entropy (CE) loss with logits $\mathbf{z}$ and label $\mathbf{y}$.
Following prior work, a detector classifies an input by thresholding its OOD score $s(\theta,\mathbf{x})$:
\begin{equation}
    G_\theta(\mathbf{x};\gamma)=
    \left\{ 
    \begin{array}{lc}
        \text{ID,} & \text{if} \ \ s(\theta, \mathbf{x} ) \leq \gamma \\
        \text{OOD,} &  \text{otherwise} \\
    \end{array}
    \right.
\end{equation}
where $\gamma$ is the detection threshold. The scores are used only at inference, e.g., MSP~\cite{hendrycks2016baseline} or Energy~\cite{liu2020energy}. If an input is classified as ID, its predicted class is $\arg\max_{k\in\Yin}\mathbf{z}_k$. At inference, the OOD score and threshold determine whether an input is accepted as ID, while the largest ID logit determines its class label after acceptance. If ID and OOD samples receive similar OOD scores, a tail sample may be incorrectly rejected as OOD. If its correct-class logit is not sufficiently larger than the other ID logits, it may instead be assigned to the wrong ID class. Since the OOD score is also computed from the logits, changes in the ID logits may affect both decisions.

Long-tailed OOD training has two empirical gaps. First, $P_{\mathrm{aux}}$ may not cover real OOD samples near head classes, forming the auxiliary-to-real OOD gap. Second, the few observed tail samples cover only part of the real tail distribution $P_{\mathcal{T}}$, forming the empirical-to-real tail gap. These gaps cause OOD-to-head and tail-to-OOD false detections, respectively, motivating our proposed EHNO and EDFT.

\section{Proposed Method}

\subsection{Overview of AsymOOD}

To address the auxiliary-to-real OOD gap and the empirical-to-real tail gap, we propose \method{}, as illustrated in Figure~\ref{fig:method_framework}. During training, a shared encoder maps ID and auxiliary OOD inputs to features. For OOD data, EHNO selects auxiliary OOD features whose top ID prediction belongs to the head classes and perturbs them to further increase their head class logits, producing harder OOD features for the original OE or OCL objective. For ID data, EDFT searches for bounded perturbations of tail classes that increase the ID loss while keeping their labels unchanged. The resulting features are then fed into the classifier to obtain the logits $\mathbf{z}$. AsymOOD is trained using the overall loss $\mathcal{L}$ for both ID and OOD data, as formulated in Eq.~\eqref{eq:full_objective}. 

\subsection{EHNO: Exposing Head-Near Outliers}

As real OOD data are unavailable during training, EHNO exposes harder auxiliary OOD examples through feature perturbation for better generalization ability. Auxiliary OOD data provide supervision for preventing OOD inputs from receiving high classification confidence on ID classes, but many of the induced auxiliary OOD data are already easy to detect and lack discrimination between classes, resulting in limited OOD detection performance. This limitation is especially critical under long-tailed training, where the assigned OOD data tend to fall in the data-rich head classes $\mathcal H$ with high confidence, which we call \textit{head-near auxiliary OOD samples}. EHNO selects these samples and perturbs their features to further increase the logits of head classes. It then keeps their original OOD labels and applies the original OOD objective to the perturbed features, which alleviates the tendency of the model to classify OOD inputs as head classes.

For the auxiliary OOD set $\Daux=\{\tilde{\mathbf{x}}_j\}_{j=1}^{m}$, let $\tilde{\mathbf h}_j=f_\theta(\tilde{\mathbf x}_j)$ and $\tilde{\mathbf z}_j=g_\theta(\tilde{\mathbf h}_j)$ denote the feature and logit vector of the $j$-th sample, respectively. EHNO selects the samples whose current ID prediction belongs to $\mathcal{H}$:

\begin{equation}
    \mathcal{J}_{\mathcal{H}}
    =
    \left\{
    j \in \{1,\ldots,m\} :
    \arg\max_{k\in\Yin} \tilde{z}_{j,k}
    \in \mathcal{H}
    \right\},
    \label{eq:ehno_selection}
\end{equation}
where $\tilde z_{j,k}$ is the logit of the $j$-th auxiliary sample for the $k$-th ID class. For a selected sample, we aggregate its logits over all head classes by:
\begin{equation}
    A_{\mathcal{H}}(\tilde{\mathbf h}_j)
    =
    \log\sum_{k\in\mathcal{H}}\exp(\tilde{z}_{j,k}/\tau),
\label{eq:head_class_score}
\end{equation}
where $\tau>0$ is a temperature. EHNO then calculates a one-step perturbation for each $j\in\mathcal{J}_{\mathcal{H}}$:
\begin{equation}
    \tilde{\mathbf{h}}_j^{+}
    =
    \tilde{\mathbf{h}}_j
    +
    \epsilon_{\mathrm{EHNO}}
    \frac{\nabla_{\tilde{\mathbf{h}}_j}A_{\mathcal{H}}(\tilde{\mathbf{h}}_j)}
    {\|\nabla_{\tilde{\mathbf{h}}_j}A_{\mathcal{H}}(\tilde{\mathbf{h}}_j)\|_2},
    \label{eq:ehno_perturb}
\end{equation}
where $\epsilon_{\mathrm{EHNO}}$ is the perturbation radius. The ascent direction increases the aggregated logits of head classes, moving the selected OOD feature toward regions in feature space where the classifier produces stronger head responses. Applying the unchanged OOD label to the perturbed logits penalizes the overconfidence of being recognized as a head sample.

Given the perturbed features $\tilde{\mathbf{h}}_j^{+}$ in Eq.~\eqref{eq:ehno_perturb}, we obtain the corresponding logits $\tilde{\mathbf{z}}_j^{+}=g_\theta(\tilde{\mathbf{h}}_j^{+})$. Let $\tilde{\mathbf{Z}}_{\mathcal{H}}^{+}=\{\tilde{\mathbf{z}}_j^{+}\}_{j\in\mathcal{J}_{\mathcal{H}}}$ and $Y_{\mathcal{H}}^{\mathrm{out}}$ denote the corresponding labels selected from $Y_\mathrm{aux}^{\mathrm{out}}$ for OOD training. When $\mathcal{J}_{\mathcal H}$ is nonempty, EHNO adapts the OOD term in Eq.~\eqref{eq:ori_objective} as:
\begin{equation}
    \mathcal{L}_{\mathrm{OOD}}^{\mathrm{EHNO}}
    =
    \kappa
    \mathcal{L}_{\mathrm{OOD}}(\tilde{\mathbf{Z}}_\mathrm{aux},Y_\mathrm{aux}^{\mathrm{out}})
    +
    (1-\kappa)
    \mathcal{L}_{\mathrm{OOD}}(\tilde{\mathbf{Z}}_{\mathcal{H}}^{+},Y_{\mathcal{H}}^{\mathrm{out}}),
    \label{eq:ehno_adapter}
\end{equation}
where $\kappa=|\Daux|/(|\Daux|+|\mathcal{J}_{\mathcal{H}}|)$ balances the vanilla and perturbed OOD features. Eq.~\eqref{eq:ehno_adapter} adds the perturbed OOD features while retaining the vanilla auxiliary OOD term. When no auxiliary OOD samples are assigned to head classes, EHNO reduces to the vanilla OOD loss. Otherwise, it adds harder OOD training examples near the regions of head classes, helping reduce the auxiliary-to-real OOD gap and OOD-to-head false detection.

\subsection{EDFT: Expanding Distributional Features for Tail}

EHNO tackles OOD-to-head false detection in the OOD branch, but it still leaves the tail-to-OOD problems caused by limited tail supervision. Since only a few tail samples are observed during training, the underlying distribution of tail classes is often underestimated, causing unseen tail inputs to receive low ID confidence. EDFT protects the tail region by performing a worst-case search of perturbations for tail samples and expanding the tail distribution in the feature space, and thus alleviates misclassifying the tail samples as OOD ones.

For ID features $\mathbf{H}_\mathrm{in}=[\mathbf{h}_1,\ldots,\mathbf{h}_n]^\top$ with labels $Y_\mathrm{in}=(y_1,\ldots,y_n)$, we denote the introduced perturbation as $\Delta_\mathrm{in}=[\boldsymbol{\delta}_1,\ldots,\boldsymbol{\delta}_n]^\top$, constrained to the set:
\begin{equation}
    \begin{aligned}
        \mathcal{C}_{\mathcal{T}}(\epsilon_{\mathrm{EDFT}})
        =\{\Delta_\mathrm{in}:\ &\|\boldsymbol{\delta}_i\|_2\leq\epsilon_{\mathrm{EDFT}}\ \text{if}\ y_i\in\mathcal{T},\\
        &\boldsymbol{\delta}_i=0\ \text{if}\ y_i \notin \mathcal{T}\},
    \end{aligned}
    \label{eq:tail_set}
\end{equation}
where $\epsilon_{\mathrm{EDFT}}$ is the local feature perturbation radius. We denote $\mathbf{Z}_\mathrm{in}(\Delta_\mathrm{in})=\{g_\theta(\mathbf{h}_i+\boldsymbol{\delta}_i)\}_{i=1}^n$ as the logits of the perturbed ID features. EDFT searches for the local worst-case perturbation under the ID loss:

\begin{equation}
    \Delta_\mathrm{in}^\star
    =
    \arg\max_{\Delta_\mathrm{in}\in\mathcal{C}_{\mathcal{T}}(\epsilon_{\mathrm{EDFT}})}
    \mathcal{L}_{\mathrm{ID}}(\mathbf{Z}_\mathrm{in}(\Delta_\mathrm{in}),Y_\mathrm{in}).
    \label{eq:tail_inner}
\end{equation}

Starting from the unperturbed features, i.e., $\Delta_\mathrm{in} = 0$, let $\mathbf{g}_i=\nabla_{\boldsymbol{\delta}_i}\mathcal{L}_{\mathrm{ID}}(\mathbf{Z}_\mathrm{in}(\Delta_\mathrm{in}), Y_\mathrm{in})$ and each tail perturbation is updated by gradient ascent:

\begin{equation}
    \boldsymbol{\delta}_i\leftarrow
    \Pi_{\|\delta\|_2\leq\epsilon_{\mathrm{EDFT}}}
    \left[
    \boldsymbol{\delta}_i+\eta_{\mathrm{EDFT}}
    \frac{\mathbf{g}_i}{\|\mathbf{g}_i\|_2}
    \right],
    \label{eq:tail_update}
\end{equation}
where $\eta_{\mathrm{EDFT}}>0$ is the step size and $\Pi$ projects the update onto the radius-$\epsilon_{\mathrm{EDFT}}$ ball. The final ID loss is computed based on the logits produced by the perturbed features:

\begin{equation}
    \mathcal{L}_{\mathrm{ID}}^{\mathrm{EDFT}}
    =
    \mathcal{L}_{\mathrm{ID}}(\mathbf{Z}_\mathrm{in}(\Delta_\mathrm{in}^\star),Y_\mathrm{in}).
    \label{eq:edft_loss}
\end{equation}
EDFT applies perturbations only to tail samples, whose few training examples cover limited tail variations. Optimizing these perturbed features with the original ID labels encourages the model to recognize nearby variations as the same tail classes, while using them only in the ID branch avoids confusion with auxiliary OOD supervision. In this way, EDFT expands the empirical coverage of tail classes and helps reduce the empirical-to-real tail gap and tail-to-OOD false detection.

\subsection{Overall Training Objective}

The overall training objective of \method{} for both ID and auxiliary OOD data can be rewritten as:
\begin{equation}
    \mathcal{L}
    =
    \mathcal{L}_{\mathrm{ID}}^{\mathrm{EDFT}}
    +
    \lambda_{\mathrm{OOD}}\mathcal{L}_{\mathrm{OOD}}^{\mathrm{EHNO}}.
    \label{eq:full_objective}
\end{equation}
The proposed EHNO can be used for both OE and OCL methods, as provided in the Experiment section. For OE, it applies the uncertainty-based OOD loss without requiring exact OOD class labels. For OCL, it uses the class label of the vanilla objective in Eq.~\eqref{eq:Lood}. EDFT applies the existing ID objective to the perturbed tail features. 

The two perturbation procedures reflect their distinct goals: EHNO uses a single directed ascent step to locally strengthen head responses on selected OOD features, whereas EDFT performs iterative projected gradient ascent on the ID loss to search for harder neighborhood variations around scarce tail samples. Given these perturbations, minimizing Eq.~\eqref{eq:full_objective} promotes local robustness around head and tail boundaries without destabilizing training, as examined through the conditional bound below and our empirical sensitivity analyses. The complete algorithm, training stability diagnostics, and sample selection dynamics are provided in the Appendix.

\subsection{Theoretical Analysis}

In this section, we analyze the two risks targeted by EDFT and EHNO. The tail ID risk is the expected ID loss on the real tail distribution and reflects how well the model preserves valid tail samples as ID. The head-near OOD risk is the expected OOD loss on real OOD samples near the regions of head classes and reflects how well the model prevents them from being classified as head classes. Theorem~\ref{thm:asym_augmentation_bound} shows that these two risks can be controlled by the risks over the bounded perturbation neighborhoods constructed by EDFT and EHNO when the neighborhoods cover the corresponding real variations.

\paragraph{Risk Bound for Separate Perturbations.}
We next analyze the local perturbation neighborhoods in EHNO and EDFT. Let $\mathfrak U_{\mathcal T}$ contain the empirical distributions obtained by perturbing tail features within $\epsilon_{\mathrm{EDFT}}$ without changing their labels. $\mathfrak U_{\mathcal H}$ contains the empirical distributions obtained by perturbing the auxiliary OOD features selected in EHNO, as indicated in Eq.~\eqref{eq:ehno_perturb} along the normalized gradient of the score of head classes, related to $\epsilon_{\mathrm{EHNO}}$. For a tail distribution $P$ and an OOD feature distribution $Q$, $R_{\mathcal T}(g;P)$ and $R_{\mathcal H}^{\mathrm{OOD}}(g;Q)$ denote the corresponding expected ID and OOD losses. The risks attained by the finite searches are denoted by $\widehat R_{\mathcal T}^{\mathrm{EDFT}}$ and $\widehat R_{\mathcal H}^{\mathrm{EHNO}}$, and $\xi_{\mathcal T}$ and $\xi_{\mathcal H}$ denote the gaps between these attained risks and the largest risks in their respective perturbation sets. We further define $\operatorname{dist}_{c}(P,\mathfrak U)=\inf_{Q\in\mathfrak U}W_c(P,Q)$, where $W_c$ is a feature-space transport distance. Due to space limitations, more detailed analysis and discussion are deferred to the Appendix.
	
\begin{theorem}[Asymmetric perturbation bound]
    \label{thm:asym_augmentation_bound}
    Assume the ID and OOD losses are respectively $L_{\mathcal T}$- and $L_{\mathcal H}$-Lipschitz under the transport cost $c$. For any classifier $g$,
    \begin{equation}
        \begin{aligned}
            &R_{\mathcal T}(g;P_{\mathcal T})
            +\lambda_{\mathrm{OOD}} R_{\mathcal H}^{\mathrm{OOD}}(g;Q_{\mathcal H})\\
            &\leq
            \widehat R_{\mathcal T}^{\mathrm{EDFT}}(g)
            +\xi_{\mathcal T}(g)\\
            &\quad+\lambda_{\mathrm{OOD}}
            \left[\widehat R_{\mathcal H}^{\mathrm{EHNO}}(g)+\xi_{\mathcal H}(g)\right]\\
            &\quad+
            L_{\mathcal T}\operatorname{dist}_{c}(P_{\mathcal T},\mathfrak U_{\mathcal T})\\
            &\quad+
            \lambda_{\mathrm{OOD}} L_{\mathcal H}\operatorname{dist}_{c}(Q_{\mathcal H},\mathfrak U_{\mathcal H}).
        \end{aligned}
        \label{eq:asym_augmentation_bound_compact}
    \end{equation}
\end{theorem}
The terms $\widehat{R}^{\mathrm{EDFT}}_{\mathcal T}+\xi_{\mathcal T}$ and $\widehat{R}^{\mathrm{EHNO}}_{\mathcal H}+\xi_{\mathcal H}$ correspond to the largest risks within the bounded neighborhoods considered by EDFT and EHNO, while the two distance terms measure how well these neighborhoods cover the real tail and relevant OOD distributions. Therefore, optimizing the perturbed samples can tighten the bound when the neighborhoods provide coverage of the corresponding real variations. If $P_{\mathcal T}\in\mathfrak{U}_{\mathcal T}$ and $Q_{\mathcal H}\in\mathfrak{U}_{\mathcal H}$, the distance terms vanish. However, this does not justify arbitrarily large radii, because overly large perturbations may leave the valid tail distribution or the local OOD region modeled by EHNO. Overall, Theorem~\ref{thm:asym_augmentation_bound} provides a conditional risk decomposition that explicitly separates tail ID risk from OOD risk conditioned on head predictions, along with their search and coverage residuals, thereby motivating distinct supervision for the two branches. The proof is provided in the Appendix.

\begin{table*}[t]
\centering
\resizebox{0.95\textwidth}{!}{
    \begin{tabular}{c l c c c c c c c c}
        \toprule
        \multicolumn{10}{c}{\textbf{OOD detection performance: AUROC $\uparrow$ / FPR@95 $\downarrow$}} \\
        \cmidrule(lr){4-10}
        & & & \multicolumn{2}{c}{\textit{Near-OOD}} 
        & \multicolumn{4}{c}{\textit{Far-OOD}} 
        & \\
        \cmidrule(lr){4-5} \cmidrule(lr){6-9}
        & Method & ID Acc. & CIFAR-100/10 & TIN & LSUN & SVHN & Texture & Places365 & Average \\
        \midrule
        
        \multirow{13}{*}{\rotatebox{90}{CIFAR-10-LT}}
        & OE
        & 73.84 
        & 83.40/56.96 
        & 86.14/47.78 
        & 91.35/27.86 
        & 95.10/16.15 
        & 92.59/25.10 
        & 90.07/34.04 
        & 89.77/34.65 \\

        & PASCL
        & 75.28 
        & 82.70/54.33 
        & 84.10/47.53 
        & 90.87/28.54 
        & 90.27/21.55 
        & 89.16/29.44 
        & 88.05/35.64 
        & 87.53/36.17 \\
        
        & PASCL$+$ImOOD
        & 74.49
        & 82.79/55.05
        & 85.30/46.60
        & 90.77/29.02
        & 92.62/23.19
        & 90.87/28.45
        & 88.85/35.34
        & 88.53/36.27 \\
        
        & \procell{PASCL$+$\method{}} 
        & \procell{77.50} 
        & \procell{85.57/53.26} 
        & \procell{87.65/43.55} 
        & \procell{93.18/25.83} 
        & \procell{97.37/10.27} 
        & \procell{93.27/23.71} 
        & \procell{91.59/32.39} 
        & \procell{91.44/31.50} \\
        
        & COCL
        & 81.23 
        & 83.89/55.81 
        & 88.33/48.94 
        & 94.93/\best{22.52} 
        & 96.75/13.91 
        & 95.62/\best{20.62} 
        & 92.96/31.52 
        & 92.08/32.22 \\
        
        & COCL$+$ImOOD
        & 81.75
        & \best{87.40}/\second{52.43}
        & \second{90.18}/47.80
        & \second{95.02}/27.29
        & 96.61/9.77
        & \second{95.66}/23.07
        & \second{93.80}/33.57
        & \second{93.11}/32.32 \\
        
        & \procell{COCL$+$\method{}} 
        & \procell{82.07}
        & \procell{\second{86.58}/53.26} 
        & \procell{\best{90.32}/47.23} 
        & \procell{\best{95.81}/\second{23.07}} 
        & \procell{97.71/8.58} 
        & \procell{\best{95.77}/21.83} 
        & \procell{\best{94.34}/30.66} 
        & \procell{\best{93.42}/\best{30.77}} \\
        
        & EAT
        & 80.90 
        & 85.04/54.27
        & 87.46/43.15 
        & 92.05/25.04 
        & 97.32/16.49
        & 93.35/23.42
        & 90.89/\second{30.13}
        & 91.02/32.08 \\
        
        & EAT$+$ImOOD
        & 80.37
        & 85.89/53.55
        & 87.99/\second{39.86}
        & 91.47/26.22
        & 96.12/17.40
        & 94.36/\second{20.67}
        & 90.83/\best{29.77}
        & 91.11/\second{31.25} \\
        
        & \procell{EAT$+$\method{}}
        & \procell{80.97}
        & \procell{86.24/\best{52.21}}
        & \procell{88.73/\best{39.10}}
        & \procell{91.52/27.98}
        & \procell{96.20/13.20}
        & \procell{92.93/24.72}
        & \procell{90.68/31.13}
        & \procell{91.05/31.39} \\
        
        & PATT
        & \second{83.85}
        & 82.21/58.22 
        & 85.03/50.39 
        & 93.11/28.61 
        & \second{98.00}/\second{7.21} 
        & 89.24/38.85 
        & 90.29/37.12 
        & 89.65/36.73 \\
        
        & PATT$+$ImOOD
        & 83.13
        & 83.68/53.92
        & 85.23/47.60
        & 86.79/44.88
        & 95.90/17.97
        & 87.08/48.51
        & 88.20/41.88
        & 87.81/42.46 \\
        
        & \procell{PATT$+$\method{}} 
        & \procell{\best{84.98}} 
        & \procell{84.65/53.06} 
        & \procell{87.34/42.62} 
        & \procell{94.31/23.55} 
        & \procell{\best{98.08}/\best{5.85}} 
        & \procell{91.56/32.56} 
        & \procell{92.29/30.75} 
        & \procell{91.37/31.40} \\
        
        \midrule
        
        \multirow{13}{*}{\rotatebox{90}{CIFAR-100-LT}}
        & OE
        & 39.04 
        & 62.23/80.64 
        & 68.04/76.66 
        & 77.10/63.98 
        & 77.61/58.04 
        & 76.71/68.28 
        & 75.80/65.72 
        & 72.91/68.89 \\

        & PASCL
        & 43.24 
        & 63.34/79.31 
        & 63.61/78.86 
        & 68.67/75.33 
        & 76.69/65.27
        & 75.11/69.69
        & 75.77/66.52 
        & 70.53/72.50 \\
        
        & PASCL$+$ImOOD
        & 42.76
        & 62.31/79.46
        & 68.75/75.92
        & 76.89/65.38
        & 78.58/59.29
        & 76.11/69.71
        & 75.89/66.43
        & 73.09/69.36 \\
        
        & \procell{PASCL$+$\method{}} 
        & \procell{43.25} 
        & \procell{\best{65.03}/77.11} 
        & \procell{69.62/74.42} 
        & \procell{78.15/61.32} 
        & \procell{80.82/42.99} 
        & \procell{76.83/67.77} 
        & \procell{76.67/63.97} 
        & \procell{74.52/64.60} \\
        
        & COCL
        & 46.32 
        & 62.06/94.37 
        & \second{71.56}/85.32 
        & 81.31/78.13 
        & 78.50/90.83 
        & \second{82.12}/\second{64.63} 
        & 79.90/77.00 
        & 75.91/81.71 \\
        
        & COCL$+$ImOOD
        & 46.10
        & 62.37/94.53
        & 71.24/85.88
        & \best{82.07}/74.73
        & 77.57/89.43
        & 79.75/70.07
        & \best{80.58}/75.64
        & 75.60/81.70 \\
        
        & \procell{COCL$+$\method{}} 
        & \procell{46.74} 
        & \procell{62.77/93.59} 
        & \procell{70.98/84.57} 
        & \procell{\second{81.47}/73.77} 
        & \procell{81.96/83.70} 
        & \procell{\best{83.60}/\best{57.45}} 
        & \procell{\second{80.32}/73.47} 
        & \procell{\best{76.85}/77.76} \\
        
        & EAT
        & 46.13 
        & 61.62/\second{77.97} 
        & 68.34/74.89 
        & 81.09/\best{55.02} 
        & 83.11/47.78 
        & 80.27/67.53 
        & 78.28/\second{60.85} 
        & 75.45/64.01 \\
        
        & EAT$+$ImOOD
        & 45.27
        & 60.90/78.63
        & 67.36/75.87
        & 78.51/\second{56.23}
        & 79.12/51.41
        & 81.69/65.50
        & 76.32/\best{60.81}
        & 73.98/64.74 \\
        
        & \procell{EAT$+$\method{}}
        & \procell{46.10}
        & \procell{62.97/\best{76.47}}
        & \procell{69.22/\second{73.96}}
        & \procell{79.93/61.07}
        & \procell{87.40/40.35}
        & \procell{80.29/68.50}
        & \procell{75.75/63.34}
        & \procell{75.93/63.95} \\
        
        & PATT
        & 50.07 
        & 63.09/84.58 
        & \best{71.67}/\best{72.93} 
        & 75.80/65.39 
        & \second{95.91}/\second{17.58} 
        & 74.93/71.69 
        & 76.35/66.08 
        & 76.29/\second{63.04} \\
        
        & PATT$+$ImOOD
        & \second{50.24}
        & 63.00/84.05
        & 67.77/76.92
        & 73.20/69.59
        & 94.01/28.59
        & 71.97/74.49
        & 70.33/74.86
        & 73.38/68.08 \\
        
        & \procell{PATT$+$\method{}} 
        & \procell{\best{50.35}} 
        & \procell{\second{63.94}/81.53} 
        & \procell{70.84/74.61} 
        & \procell{76.67/67.13} 
        & \procell{\best{96.16}/\best{15.37}} 
        & \procell{75.59/65.41} 
        & \procell{75.84/69.69} 
        & \procell{\second{76.51}/\best{62.29}} \\
        
        \bottomrule
    \end{tabular}
}
\caption{OOD detection performance (\%) on CIFAR-10-LT and CIFAR-100-LT. Results are reported as AUROC $\uparrow$ / FPR@95 $\downarrow$, and the `Average' column summarizes the average AUROC / FPR@95 results across all OOD datasets. ID Acc. denotes ID classification accuracy (\%). The best and second-best results are marked in \textbf{bold} and \underline{underlined}.}
\label{tab:ood_detection_combined}
\end{table*}

\section{Experiments}
	
\subsection{Experimental Setup}

\textbf{Datasets.} Following previous works~\cite{wang2022partial,wei2024eat,he2025long}, we evaluate on CIFAR-10-LT, CIFAR-100-LT~\cite{cao2019learning}, and ImageNet-LT~\cite{liu2019large}, using TinyImages80M~\cite{torralba200880} as the surrogate auxiliary OOD training set for CIFAR-10-LT and CIFAR-100-LT, and ImageNet-Extra for ImageNet-LT. We set the default imbalance ratio to 100, i.e., $n_1/ n_K = 100$, for all the ID datasets. For CIFAR-10-LT and CIFAR-100-LT, the other CIFAR datasets and Tiny ImageNet~\cite{le2015tiny} serve as near-OOD test sets. The far-OOD test sets are LSUN~\cite{yu2015lsun}, SVHN~\cite{netzer2011reading}, Texture~\cite{cimpoi2014describing}, and Places365~\cite{zhou2017places} from SC-OOD~\cite{yang2021semantically}. We use ImageNet-1k-OOD~\cite{wang2022partial} to evaluate ImageNet-LT.

\textbf{Baselines.}
We compare with MSP~\cite{hendrycks2016baseline}, OE~\cite{hendrycksdeep}, EnergyOE~\cite{liu2020energy}, EAT~\cite{wei2024eat}, PASCL~\cite{wang2022partial}, Class Prior~\cite{jiang2023detecting}, BERL~\cite{choi2023balanced}, COCL~\cite{miao2024out}, and PATT~\cite{he2025long}. We also compare with ImOOD~\cite{liu2024rethinking}, a training-time calibration method attached to the same vanilla approaches.

\textbf{Metrics.}
Following existing settings~\cite{wang2022partial,miao2024out,he2025long}, we report AUROC, AUPR-In, AUPR-Out, and FPR@95 for OOD detection, and ID accuracy for recognition. AUROC summarizes ranking quality over all thresholds, and a higher value indicates stronger ID/OOD separation. AUPR-In treats ID samples as the positive class, whereas AUPR-Out treats OOD samples as the positive class. FPR@95 measures the fraction of OOD samples incorrectly accepted as ID when the ID true-positive rate is fixed at 95\%; lower values indicate better OOD rejection.

\textbf{Implementation Details.}
All configurations follow their corresponding long-tailed OOD methods. The two perturbation radii are selected sequentially on validation data disjoint from both the training sets and the test OOD benchmarks~\cite{hendrycksdeep}, and are kept fixed across datasets within each paradigm. All experiments are conducted under three seeds. As OE and OCL employ different OOD objectives and exhibit distinct feature scales and classifier structures, we adopt separate radius settings for the two families. Specifically, we set $\epsilon_{\mathrm{EHNO}}=0.01$ and $\epsilon_{\mathrm{EDFT}}=0.1$ for OE methods, and $\epsilon_{\mathrm{EHNO}}=10$ and $\epsilon_{\mathrm{EDFT}}=0.01$ for OCL methods. Further ablation, visualization, efficiency analyses, and training details are provided in the Appendix.

\begin{table}[t]
    \centering
    \resizebox{\columnwidth}{!}{
        \begin{tabular}{l c c c c c c}
            \toprule
            Method & AUROC $\uparrow$ & AUPR-In $\uparrow$ & AUPR-Out $\uparrow$ & FPR@95 $\downarrow$ & ID Acc. $\uparrow$ \\
            \midrule
            MSP & 53.81 & 37.68 & 51.63 & 90.15 & 39.65 \\
            OE & 66.33 & 43.17 & 68.29  & 89.96 & 40.13 \\
            EnergyOE & 64.76 & 44.63 & 64.77  & 87.72 & 38.50 \\
            Class Prior & 70.43 & 45.26 & 84.82  & 77.63 & 46.83 \\
            BERL & 71.16 &  45.97 & 85.63  & 76.98 & 50.42 \\
            PASCL & 68.00 & 44.32 & 70.15 & 87.53 & 45.49  \\
            COCL & 71.85 & \best{46.76} & 86.21 & 75.60 & 51.11 \\
            \midrule
            PASCL$+$ AsymOOD & 68.78 & 45.47 & 70.50 & 86.62 & 46.84 \\
            COCL$+$AsymOOD & \best{72.36} & 45.87 & \best{89.81} & \best{73.51} & \best{52.74} \\
            \bottomrule
        \end{tabular}
    }
    \caption{OOD detection performance on ImageNet-LT. ID Acc. denotes the overall ID classification accuracy (\%). The best results are marked in \textbf{bold}. }
    \label{tab:imagenet_results}
\end{table}

\subsection{Main Results}

This section compares each long-tailed OOD detection method with its ImOOD and \method{} variants under the same training and evaluation protocol. To further verify the generality of our framework on large-scale data, we evaluate two representative methods on ImageNet-LT, i.e., PASCL and COCL, representing the OE and OCL paradigms, respectively. The goal of \method{} is to improve OOD detection performance while enhancing ID recognition, which achieves a better ID-OOD trade-off. Table~\ref{tab:ood_detection_combined} reports the ID classification accuracy and OOD detection results on CIFAR-LT, while Table~\ref{tab:imagenet_results} shows the results of ImageNet-LT.

As shown in Table~\ref{tab:ood_detection_combined}, on CIFAR-10-LT, CIFAR-100-LT, \method{} generally improves OOD detection while preserving or improving ID accuracy for PASCL, COCL, and PATT. Its gains are also more consistent than ImOOD, suggesting that class-dependent calibration alone does not fully address the gaps between the observed and real OOD and tail distributions. The relatively modest overall gain on EAT is largely due to partial overlap with its CutMix augmentation for tail classes. Nevertheless, EDFT complements image augmentation by exploring feature variations around scarce tail samples, improving both tail recognition and OOD detection on CIFAR-100-LT as detailed in the Appendix. On ImageNet-LT shown in Table~\ref{tab:imagenet_results}, \method{} improves AUROC, FPR@95, and ID accuracy for both PASCL and COCL. In particular, COCL+AsymOOD achieves the best AUROC, AUPR-Out, FPR@95, and ID accuracy among the compared methods, although its AUPR-In is slightly lower than vanilla COCL. Moreover, evaluations across three random seeds confirm that these improvements remain consistent with low variance. Complete multi-seed results and additional comparisons against general OOD perturbation methods such as DAL and W-DOE are provided in the Appendix.

\subsection{Ablation Study}\label{sec:ablation}

To isolate the two asymmetric adaptations, we conduct an ablation study on CIFAR-100-LT, using two representative categories in long-tailed OOD detection approaches, i.e., PASCL and COCL. All other settings follow the protocol of the main experiment. We compare the vanilla PASCL and COCL with our two ablated plug-in variants, i.e., EHNO and EDFT, and the proposed \method{}. The full variant should combine these effects by improving OOD detection without losing ID accuracy compared to the vanilla methods. The ablation results are shown in Table~\ref{tab:component_ablation_pascl}.

For both base methods, EHNO raises AUROC and lowers FPR@95, whereas EDFT yields the highest overall accuracy and improves tail accuracy. Notably, EDFT alone also improves AUROC because this OOD metric depends on the relative scores between ID and OOD samples, and strengthening ID confidence on tail samples reduces their false rejection. Combining both components in \method{} achieves the best OOD detection results and tail accuracy while keeping overall ID accuracy above the corresponding baseline. 


\begin{table}[t]
\centering
\resizebox{\columnwidth}{!}{
    \begin{tabular}{l c c c c c}
        \toprule
        Method & AUROC $\uparrow$ & AUPR-In $\uparrow$ & AUPR-Out $\uparrow$ & FPR@95 $\downarrow$ & ID/Tail Acc. $\uparrow$ \\
        \midrule
        PASCL & 70.53 & 73.66 & 66.66 & 72.50 & 43.24/21.56  \\
        PASCL$+$EHNO & 73.62 & 74.76 & 67.51 & 67.72 & 43.50/21.31 \\
        PASCL$+$EDFT & 73.61 & 75.21 & 67.85 & 67.38 & \best{43.62}/22.19 \\
        PASCL$+$ AsymOOD & \best{74.52} & \best{76.58} & \best{68.08} & \best{64.60} & 43.25/\best{22.47} \\
        \midrule
        COCL & 75.91 &  77.26 & 71.27 & 81.71 & 46.32/29.13 \\
        COCL$+$EHNO & 76.14 & 77.69 & 71.72 & 79.98 & 46.59/30.06 \\
        COCL$+$EDFT & 76.23 & 77.59 & 71.07 & 81.25 & \best{47.07}/30.41 \\
        COCL$+$AsymOOD & \best{76.85} & \best{78.11} & \best{72.89} & \best{77.76} & 46.74/\best{30.75} \\
        \bottomrule
    \end{tabular}
}
\caption{Component ablation on CIFAR-100-LT with PASCL and COCL. ID and Tail Acc. denote the overall and tail ID classification accuracy (\%), respectively.}\label{tab:component_ablation_pascl}
\end{table}

\begin{figure}[t]
\centering
\includegraphics[width=0.48\textwidth]{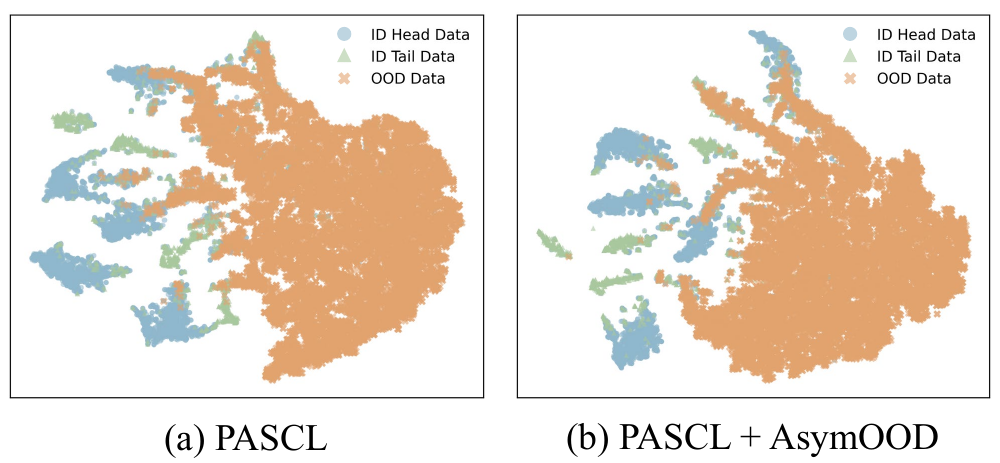}
\caption{t-SNE visualization on CIFAR-10-LT and OOD data with PASCL as the vanilla method. Blue circles denote ID head samples, green triangles denote ID tail samples, and orange crosses denote OOD samples.}
\label{fig:vis}
\end{figure}

\subsection{Visualization}\label{subsec:vis}

To intuitively validate the effectiveness of \method{}, we further illustrate the embedding features for the ID head, tail, and real OOD data using t-SNE~\cite{van2008visualizing}. Figure~\ref{fig:vis} visualizes the learned feature space before and after adding \method{} to PASCL, where CIFAR-10-LT is the ID data, and SVHN is the OOD data. More visualization results are provided in the Appendix.

After applying \method{}, OOD features show less visual overlap with ID regions while tail samples remain in compact ID neighborhoods. The qualitative results in Figure~\ref{fig:vis} also align with the improvement in Table~\ref{tab:ood_detection_combined}, and further support the effectiveness of our method.

\subsection{Hyperparameter Sensitivity}\label{subsec:sen}

We vary both perturbation radii over several orders of magnitude for PASCL and COCL. $\epsilon_{\mathrm{EHNO}}$ in EHNO determines how strongly the selected auxiliary OOD data move toward head feature space, while $\epsilon_{\mathrm{EDFT}}$ in EDFT determines the neighborhood covered around scarce tail features.

\begin{figure}[t]
    \centering
    \includegraphics[width=0.42\textwidth]{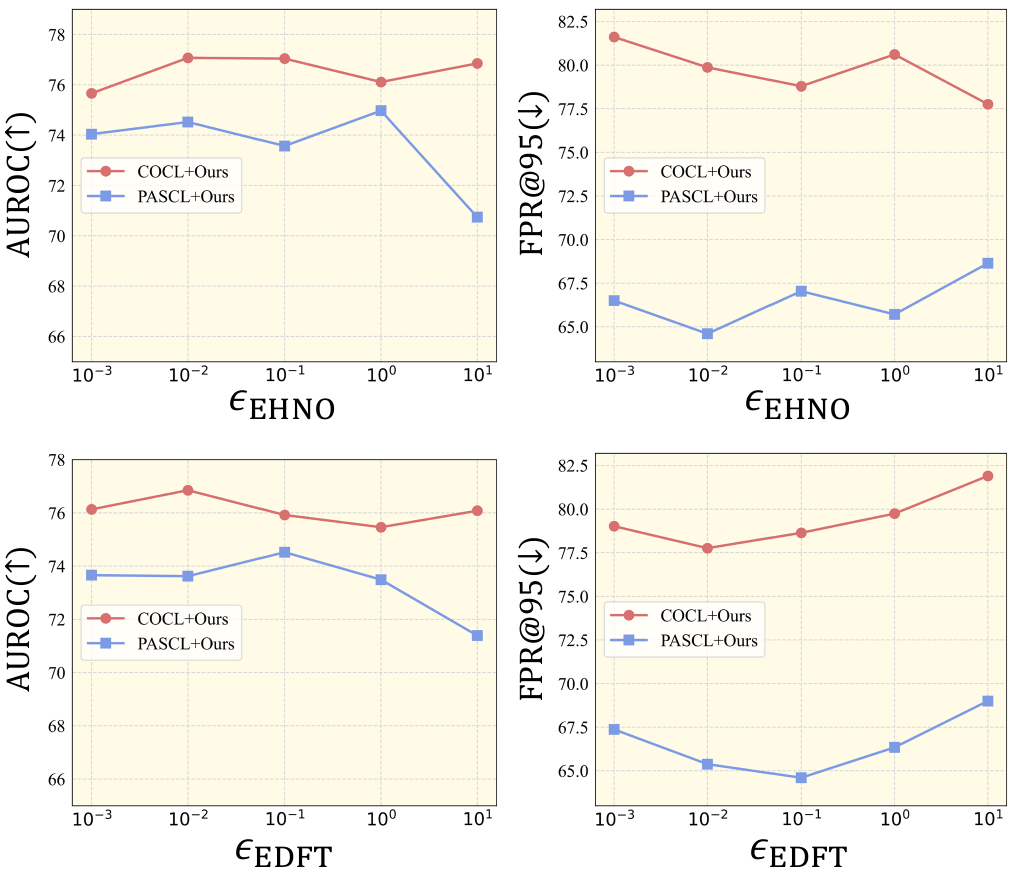}
    \caption{Sensitivity to $\epsilon_{\mathrm{EHNO}}$ (top) and $\epsilon_{\mathrm{EDFT}}$ (bottom) of PASCL and COCL on CIFAR-100-LT in terms of AUROC ($\uparrow$) and FPR@95 ($\downarrow$).}
    \label{fig:sensitivities}
\end{figure}

Figure~\ref{fig:sensitivities} shows that \method{} maintains stable performance across a broad range of radii and consistently outperforms vanilla PASCL in AUROC over several orders of magnitude. Moderate perturbations provide a better balance between hard outlier exposure and local ID preservation.

\section{Conclusion}

This paper has proposed \method{}, a novel plug-in asymmetric perturbation framework that includes EHNO and EDFT for long-tailed OOD detection. The key idea is to formulate OOD-to-head and tail-to-OOD errors as two coupled generalization gaps. To alleviate these gaps, EHNO perturbs auxiliary OOD samples predicted as head classes into harder OOD features toward head class regions for OOD training. EDFT learns bounded perturbations for tail ID features and optimizes the ID objective over the resulting local neighborhood. Our theoretical analysis shows that optimizing the separate bounded neighborhoods of EDFT and EHNO can control the corresponding tail ID and head-near OOD risks when these neighborhoods cover the relevant real variations. Since both perturbations are removed after training, \method{} introduces no additional inference cost. Exploring adaptive perturbation neighborhoods that account for both class-adaptive radius and boundary proximity remains a promising direction for future work.

\section{Acknowledgments}
This work was supported in part by the General Research Fund of RGC with the grants: 12201323 and 12202924, in part by the Guangdong and Hong Kong Universities ``1+1+1'' Joint Research Collaboration Scheme with the grant: 2025A0505000004 (JRCS-24-25-COMP-03), in part by the Guangdong Provincial Key Laboratory of IRADS with the grant: 2022B1212010006, and in part by the Guangdong Higher Education Upgrading Plan (2026--2030).

\bibliography{AsymOOD_AAAI}
	
\end{document}